\pdfoutput=1
\documentclass{article}
\usepackage{authblk}

\usepackage[T1]{fontenc}
\usepackage{lmodern}
\usepackage{microtype,xcolor,graphicx}
\usepackage[numbers,sort&compress]{natbib}
\newcommand{\natexlab}[1]{}
\usepackage{amsmath,amssymb,mathtools,amsthm}
\usepackage{caption,booktabs,array}
\usepackage{xurl}
\usepackage[hyperfootnotes=false]{hyperref}
\usepackage[capitalize,noabbrev]{cleveref}
\definecolor{tabblue}{HTML}{1E4671}
\definecolor{tabred}{HTML}{8C1515}
\hypersetup{unicode=true,colorlinks=true,linkcolor=tabred,citecolor=tabblue,urlcolor=tabblue,
pdftitle={Plato's Key: The Shared Geometry of Language Models},
pdfauthor={Vivien Cheng, Jerry Liu, Stuart H. Sul, Yasa Baig, Morris Yau, Christopher R\'e}}
\usepackage[margin=1.0in]{geometry}
\usepackage[skip=3.8pt, indent=0pt]{parskip}
\renewcommand{\textfraction}{0.10}

\title{\textsc{Plato's Key}: The Shared Geometry of Language Models}
\author{Vivien Cheng}
\author{Jerry Liu}
\author{Stuart H. Sul}
\author{Yasa Baig}
\author{Morris Yau}
\author{Christopher R\'e}
\affil{Stanford University}
\date{\normalsize December 21, 2026}
\begin{document}
\maketitle
\vspace{2pt}
\begingroup
\renewcommand{\thefootnote}{}
\setlength{\footnotesep}{7.65pt}
\footnotetext{Correspondence to: \texttt{vicheng@stanford.edu}.}
\footnotetext{Code: \url{https://github.com/HazyResearch/platos-key}.}
\endgroup

\vspace{20pt}

\begin{abstract}

\noindent The Platonic Representation Hypothesis posits that independently trained neural networks converge toward a shared representation of reality. If so, can a simple affine map enable one frozen large language model (LLM) to use another's hidden state as its own during inference? We introduce \textit{Plato's Key}, a closed-form affine map between a donor and a recipient LLM consisting only of centering, orthogonal alignment, and uniform scaling. Across 12 base LLMs spanning eight families and 1.5B--27B parameters, Plato's Key transfers representations of held-out facts, retaining a median 72.5\% of within-model transfer accuracy and performing on par with more expressive maps such as ridge regression and multilayer perceptrons. Plato's Key also composes transitively across model triples $A \to B \to C$ at 97.9\% of direct $A \to C$ accuracy without running $B$, and recovers stored facts a recipient fails to recall on a zero-shot prompt, which we call \textit{dark memories}. These results provide functional evidence for a shared factual geometry across LLMs, pointing toward direct model-to-model communication in latent space.

\end{abstract}

\vspace{24pt}
\begin{figure}[h!]
  \centering
  \captionsetup{margin=\leftmargini}
  \includegraphics[width=0.98\linewidth,keepaspectratio]{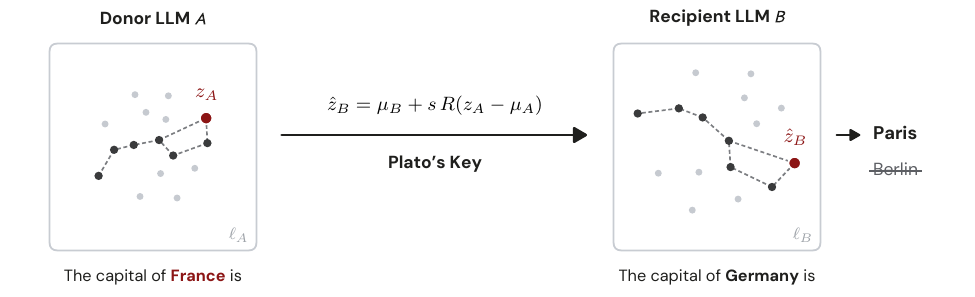}
  \vspace{6pt}
  \caption{\textbf{Plato's Key maps a single hidden state across frozen LLMs.} Dots are entity states whose relative geometry (dashed) is preserved~(\cref{sec:method}). Mapping the donor's state $z_A$ for ``France'' to $\hat{z}_B$ and patching $\hat{z}_B$ over ``Germany'' flips the recipient's output from ``Berlin'' to ``Paris'' (illustrative).}
  
  \label{fig:overview}
\end{figure}
\clearpage

\section{Introduction}
\label{sec:intro}

The Platonic Representation Hypothesis (PRH) posits that independently trained neural networks converge toward a shared representation of reality~\citep{huh2024platonic}. Recent work has found that diverse models learn structurally similar representations, sharing both local neighborhoods~\citep{groger2026aristotelian} and global relations~\citep{you2026structure} among inputs. A natural next question is whether these representations support \textit{functional transfer} across frozen large language models (LLMs), meaning a mapped hidden state from one model can be used by another as its own during a forward pass. Concretely, can we flip a recipient LLM's capital prediction from ``Berlin'' to ``Paris'' by replacing its ``Germany'' state with a donor's ``France'' state mapped into the recipient's space? Demonstrating functional transfer would show that LLMs can interact through hidden states instead of discrete text, suggesting longer-term applications in cross-model KV-cache reuse~\citep{liu2024droidspeak,fu2026cache,dery2026kv,heo2026kv,yun2026heterofold,qiu2026cachelink}, component swapping~\citep{moschella2023relative,merullo2023,gorbett2026ventriloquist}, training-free knowledge porting, and latent-space communication~\citep{pham2024let,ramesh2025communicating,du2025interlat,zou2025latentmas,peng2026statebridge}.

While a growing body of work demonstrates representational similarity across models~\citep{li2016convergent,kornblith2019similarity,huh2024platonic,sucholutsky2025getting}, shared structure alone does not imply functional transfer across frozen models~\citep{csiszarik2021similarity,braun2025not}. Similarity metrics such as centered kernel alignment (CKA)~\citep{kornblith2019similarity} and mutual $k$-nearest neighbors (mKNN)~\citep{huh2024platonic} compare representations across inputs and are agnostic to downstream computation, so they do not test whether a mapped state produces the target output in another model~\citep{ding2021grounding,csiszarik2021similarity,braun2025not,cardenas2026architecture}. Conversely, prior work has achieved functional transfer with gradient-trained adapters~\citep{lenc2015understanding,bansal2021revisiting,smith2025stitching} and unconstrained affine maps~\citep{ghandeharioun2024patchscopes,chen2025transferring} that can reshape the underlying representation geometry during alignment. Here, we ask whether a simple, geometry-preserving map suffices for functional transfer across frozen LLMs.

In this work, we introduce \textit{Plato's Key}, a closed-form affine map that enables functional transfer of hidden states from a donor to a recipient LLM~(\cref{sec:method}). To fit the map, we extract hidden states from both models on the same training prompts and apply centering, orthogonal alignment~\citep{schonemann1966generalized} via singular value decomposition (SVD), and uniform scaling to match overall activation scale, preserving relative distances and angles on the aligned subspace without distorting the geometry. At inference, we extract a donor hidden state, map it with Plato's Key, and swap the mapped state into the recipient's forward pass.

To evaluate functional transfer in a controlled setting, we test Plato's Key on single-hop factual recall~(\cref{fig:overview}). Specifically, we pair two prompts for the same relation with different entities, such as the capitals of ``Germany'' and ``France'', so the recipient outputs ``Berlin'' on its own while a successful swap flips the answer to ``Paris''. By swapping only the entity state at an early-to-middle layer, we rely on the recipient's downstream layers to retrieve the answer rather than reading out a late-layer prediction~\citep{meng2022locating,geva2023dissecting}. We measure transfer accuracy as the fraction of held-out swaps that flip the recipient to the donor's answer. Since swapping a single state does not always flip the answer even within one model, we compare cross-model transfer against within-model transfer, where the recipient swaps in its own state from the donor's prompt.

\begin{figure}[t]
  \centering
  \captionsetup{skip=6pt}
  \includegraphics[width=\linewidth]{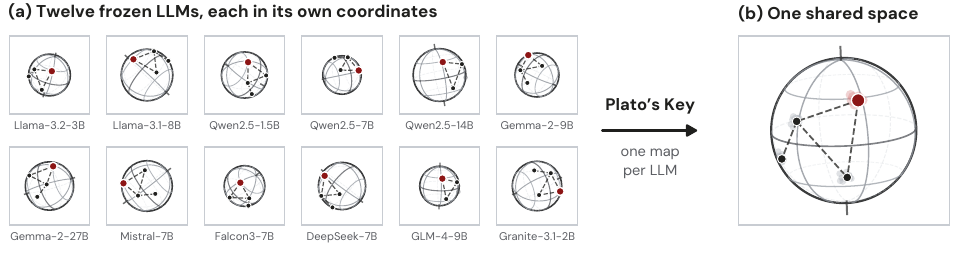}
  \caption{\textbf{One shared space for 12 frozen LLMs.} (a)~Twelve frozen LLMs represent factual geometry in different coordinate frames, differing in dimension, offset, orientation, and scale. (b)~In \cref{sec:scale}, one affine map per LLM aligns all 12 models into one shared space (illustrative).}
  \label{fig:shared_geometry}
\end{figure}

Across 12 base LLMs spanning eight families and 1.5B--27B parameters, we find:
\begin{itemize}
  \setlength{\itemsep}{0.5pt}
  \setlength{\parsep}{0pt}
  \setlength{\parskip}{0pt}
  \item \textbf{Functional transfer across families and scales~(\cref{sec:transfer}).} Plato's Key retains a median 72.5\% of within-model transfer accuracy across model pairs, reaching 40.3\% raw cross-model transfer accuracy versus 56.5\% within-model. Plato's Key also matches more expressive maps such as norm-rescaled ridge regression and multilayer perceptrons (MLPs) within 1.2 percentage points.
  \item \textbf{A compact, shared space across models~(\cref{sec:scale}).} Plato's Key retains 88.6\% of full-rank accuracy in the top 256 principal components. Across triples $A, B, C$, independently fit $A \to B$ and $B \to C$ maps compose without running $B$ at 97.9\% of direct $A \to C$ accuracy. All 12 models align into one shared space with one map each~(\cref{fig:shared_geometry}), matching fixed-layer direct transfer.
  \item \textbf{Dark-memory recovery~(\cref{sec:dark}).} LLMs often store facts they fail to output~\citep{gekhman2025insideout}. We define \textit{dark memories} as facts a model misses zero-shot yet recalls under paraphrased or few-shot prompts. When both models receive the same zero-shot prompt and the donor answers correctly, swapping a mapped donor state recovers 24.5\% of the recipient's dark memories.
\end{itemize}

These findings provide functional evidence for the PRH and suggest that separately trained LLMs share a factual representation geometry aligned by an affine map. Looking forward, transferring hidden states between models with a lightweight map could enable multi-model systems to reuse cached prefill states across scales, transfer knowledge without retraining, and communicate directly in latent space.

\setcounter{topnumber}{2}
\setcounter{bottomnumber}{0}
\setcounter{totalnumber}{2}
\renewcommand{\bottomfraction}{0.50}
\renewcommand{\textfraction}{0.10}
\setlength{\textfloatsep}{12pt plus 2pt minus 2pt}
\setlength{\intextsep}{13pt plus 2pt minus 2pt}
\captionsetup{font=small,skip=6pt}

\section{Related Work}\label{sec:related_work}

Our work builds on representational convergence, cross-model representation transfer, and mechanistic analyses of factual recall in LLMs, which inform where and how to test functional transfer of a hidden state.

\paragraph{Representational convergence.}
Whether independently trained neural networks learn similar representations is a longstanding question in machine learning~\citep{li2016convergent,sucholutsky2025getting,klabunde2025}. Similarity metrics such as RSA, SVCCA, PWCCA, CKA, and Procrustes shape metrics~\citep{kriegeskorte2008rsa,raghu2017svcca,morcos2018pwcca,kornblith2019similarity,williams2021} reveal structural agreement across diverse architectures and modalities~\citep{norelli2023asif,li2024vision,lan2024sparse,wolfram2025}. The PRH builds on these observations, proposing that models converge toward a shared statistical model of reality as they scale~\citep{huh2024platonic}. Follow-up work examines progressively stronger forms of this structure~\citep{wang2026debates}, from local neighborhoods~\citep{groger2026aristotelian} and global relations~\citep{lee2025shared,you2026structure} to shared metric and universal geometric structure~\citep{gupta2026canonicalizing,schnaus2026shared,murphy2026jacobian,hu2026concepts,acevedo2026universality}. Recent theory predicts shared linear or neighborhood structure~\citep{bangachev2026linear,doshi2026theory,karkada2026symmetry} and, in idealized settings, orthogonal alignment~\citep{liu2025proof,balestriero2026proving,maystre2025procrustes}. However, static similarity does not establish fine-grained geometric convergence or guarantee that one model can compute with another's hidden states~\citep{ding2021grounding,csiszarik2021similarity,davari2023reliability,braun2025not,zhang2026negative,cardenas2026architecture,usama2026,hoy2026native,koepke2026cave,sadeghi2026probing,qiu2026cachelink}. Plato's Key tests whether this shared geometry holds \textit{functionally} across frozen LLMs via centering, orthogonal alignment, and uniform scaling.

\paragraph{Cross-model representation transfer.}
Transferring representations across models is nontrivial because networks differ in mean offset~\citep{sun2024massive}, coordinate basis, hidden width, and activation scale. Model stitching pioneered functional transfer by connecting layers of separate networks with gradient-trained adapters~\citep{lenc2015understanding,bansal2021revisiting}. Subsequent studies learn bridges to decode hidden states, translate embeddings, or transfer features and interventions using affine maps, autoencoders, aligned causal subspaces, or many-to-many layer maps~\citep{ghandeharioun2024patchscopes,zhao2026verbalizer,chen2025transferring,oozeer2025activation,grant2025mas,jha2025harnessing,gorbett2026ventriloquist,sudakov2026learning,lindsey2024,thasarathan2025universal,jiralerspong2026crosscoders,ognev2026sharedsae,zhu2026unified}. A parallel line of work bridges models without gradient training, extending orthogonal alignment from word embeddings~\citep{xing2015normalized,smith2017offline,conneau2018word} to relative representations and Procrustes maps~\citep{moschella2023relative,maiorca2023latent,cannistraci2024bricks,achara2026multiway,anthonio2026five}. Recent work applies closed-form linear maps to cross-model steering, cross-modal alignment, latent communication, and KV-cache transfer~\citep{huang2025crossmodel,bello2025lrt,armstrong2026interpretability,balasubramanian2026masterkey,wang2026commandv,agarwal2026steering,balestriero2026reasoning,sabater2026beyond,fatehi2026intermodel,peng2026statebridge,heo2026kv,qu2026cachebridge,yun2026heterofold}, as well as residual-stream substitution for inference-time correction~\citep{armstrong2026} and multi-layer patching across small monolingual models~\citep{zhou2026crosslingual}. Here, we test whether a simple, geometry-preserving map suffices to transfer a single hidden state across diverse frozen LLM families.

\paragraph{Mechanisms of factual recall.}
Testing hidden-state transfer inside an LLM is difficult because information is usually spread across tokens and layers. Factual recall probing~\citep{petroni2019lama} and mechanistic studies let us isolate this computation. Using causal mediation~\citep{vig2020investigating,geiger2024finding} and activation patching~\citep{zhang2024towards,grant2026divergent}, prior work shows that feed-forward layers act as key-value memories, where early-to-middle layers form a lookup \textit{key} at the entity's final token and later layers read out the associated \textit{value} at the final prompt token~\citep{geva2021transformer,geva2023dissecting,meng2022locating,meng2023memit,kaplan2025tokens,ferrando2025entity}, though this localization is only partial~\citep{hase2023,makelov2024}. Beyond standard factual recall, latent-knowledge studies show that LLMs internally encode truth and store facts they miss zero-shot~\citep{burns2023discovering,azaria2023internal,marks2024geometry,orgad2025llms,gekhman2025insideout,calderon2026empty,gekhman2026thinking,laubrock2026misread}, which activation steering can surface within a single model~\citep{li2023iti,zou2023repe,rimsky2024steering}. We use factual recall and activation patching to test functional transfer across models and whether a mapped donor state recovers facts a recipient stores but misses zero-shot.

\section{Plato's Key}
\label{sec:method}

\begin{figure}[t]
  \centering
  \includegraphics[width=\linewidth]{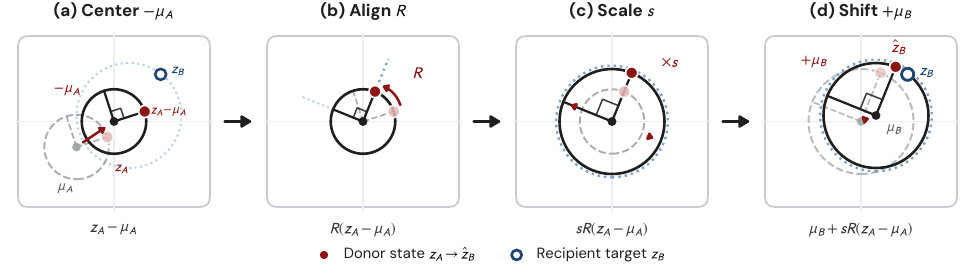}
  \vspace{-6pt}
  \caption{\textbf{Plato's Key maps hidden states in closed form.} The map (a)~centers a donor state by subtracting $\mu_A$, (b)~applies semi-orthogonal alignment $R = UV^\top$ preserving angles and distance ratios on the aligned subspace, (c)~rescales uniformly by $s = \|\tilde{Z}_B\|_F / \|\tilde{Z}_A\|_F$, and (d)~shifts by $+\mu_B$ into the recipient's space~(\cref{eq:map}).}
  \label{fig:method_steps}
\end{figure}

We present \textit{Plato's Key}, a closed-form affine map from a donor to a recipient LLM consisting only of centering, orthogonal alignment, and uniform scaling~(\cref{fig:method_steps}). Below, we explain how Plato's Key is fit and applied during the recipient's forward pass.

To transfer hidden states from donor layer $\ell_A$ to recipient layer $\ell_B$, we run both frozen models on $n$ shared training inputs and collect hidden states at a matched token position as columns of $Z_A \in \mathbb{R}^{d_A \times n}$ and $Z_B \in \mathbb{R}^{d_B \times n}$, where $d_A$ and $d_B$ are their hidden dimensions. We compute their means $\mu_A, \mu_B$ and form the centered matrices $\tilde{Z}_A = Z_A - \mu_A \mathbf{1}^\top$ and $\tilde{Z}_B = Z_B - \mu_B \mathbf{1}^\top$. Plato's Key maps a donor state $z_A \in \mathbb{R}^{d_A}$ into the recipient's space as~(\cref{fig:method_steps}):
\vspace{2pt}
{\setlength{\abovedisplayskip}{8pt}\setlength{\belowdisplayskip}{9pt}%
\setlength{\abovedisplayshortskip}{7pt}\setlength{\belowdisplayshortskip}{9pt}%
\vspace{-3pt}
\begin{equation}
  \hat{z}_B = f_{AB}(z_A) = \mu_B + s \, R (z_A - \mu_A),
  \label{eq:map}
\end{equation}}%

where the alignment matrix $R = U V^\top \in \mathbb{R}^{d_B \times d_A}$ is computed in closed form from the thin SVD $\tilde{Z}_B \tilde{Z}_A^\top = U \Sigma V^\top$, and the uniform scale is $s = \|\tilde{Z}_B\|_F / \|\tilde{Z}_A\|_F$. The map subtracts $\mu_A$ to center the donor state~(\cref{fig:method_steps}a) and applies the semi-orthogonal Procrustes matrix $R$~(generalizing \citet{schonemann1966generalized}) maximizing the inner-product alignment $\langle R\tilde{Z}_A, \tilde{Z}_B \rangle_F$ between paired centered states~(\cref{fig:method_steps}b). The map then scales uniformly by $s$ to match the two models' overall activation scales~(\cref{fig:method_steps}c) and adds $\mu_B$ to shift into the recipient's space~(\cref{fig:method_steps}d). For each donor--recipient pair, we choose the layers $(\ell_A, \ell_B)$ that give the highest validation transfer accuracy~(\cref{sec:experiments}, Appendix~\ref{app:data}).

Since $R$ is semi-orthogonal, \cref{eq:map} preserves distance ratios and angles across $\mathbb{R}^{d_A}$ when $d_A \le d_B$, and across an aligned $d_B$-dimensional subspace when $d_A > d_B$~(Appendix~\ref{app:data}). When $d_A = d_B$, this family leaves centered linear CKA~\citep{kornblith2019similarity} invariant and preserves centered mKNN~\citep{huh2024platonic}. Plato's Key therefore tests whether the same rotation-and-scaling equivalence measured by CKA and mKNN works causally inside a frozen model. While prior transfer methods often apply shear, anisotropic scaling, or nonlinear warps to bridge models, \cref{eq:map} cannot alter distance ratios or angles within the aligned subspace, so transfer succeeds only when the two models already share geometric structure.

Once Plato's Key $f_{AB}$ is fit, transferring a hidden state between two frozen models takes three steps:
\begin{enumerate}
  \setlength{\itemsep}{1.5pt}
  \setlength{\parsep}{0pt}
  \setlength{\parskip}{0pt}
  \setlength{\topsep}{2pt}
  \item We run the donor on an input and extract hidden state $z_A$ at a chosen token in layer $\ell_A$.
  \item We transform the donor state into the recipient's space with $\hat{z}_B = f_{AB}(z_A)$.
  \item We run the recipient on a target input, replace its hidden state at the corresponding token position in layer $\ell_B$ with $\hat{z}_B$, and finish the forward pass.
\end{enumerate}

For example, we can apply Plato's Key to factual recall by swapping one entity for another. We extract $z_A$ at the final token of ``France'' in ``The capital of France is'', map it to $\hat{z}_B$, and patch $\hat{z}_B$ over the final token of ``Germany'' in ``The capital of Germany is'', so the recipient outputs ``Paris''.

\section{Experiments}
\label{sec:experiments}

\begin{figure}[t]
  \centering
  \includegraphics[width=\linewidth]{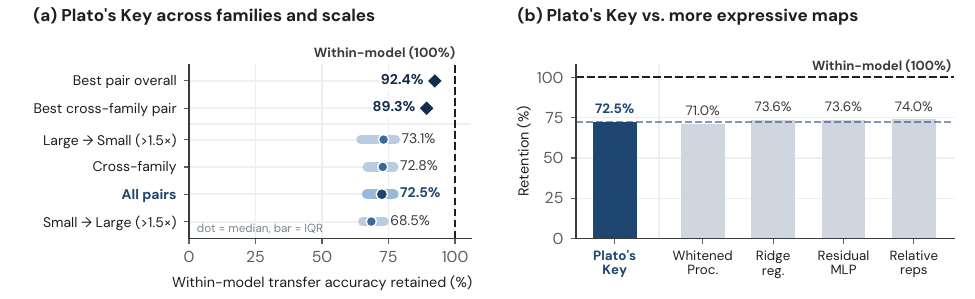}
  \caption{\textbf{Plato's Key transfers across families and scales and matches more expressive maps.} (a)~Fraction of within-model transfer accuracy retained, showing the median and interquartile range (IQR) across all 132 directed pairs of our 12 LLMs, grouped by cross-family pairs, $>1.5\times$ parameter-count differences, and top pairs. (b)~Median retention versus expressive maps rescaled to match recipient activation norm, which outperforms unrescaled least-squares fits~(\cref{tab:maps_132}).}
  \label{fig:transfer_summary}
\end{figure}

We test Plato's Key across model families and alternative maps~(\cref{sec:transfer}), check whether pairwise alignments form one shared space~(\cref{sec:scale}), and evaluate dark-memory recovery~(\cref{sec:dark}).

\paragraph{Experimental setup.}
We study 12 open-weight base LLMs spanning 1.5B--27B parameters across eight families, including Llama, Qwen, Gemma, Mistral, and DeepSeek~(Appendix~\ref{app:data}, \cref{tab:models}), giving 132 directed donor--recipient pairs. All experiments use 8,800 single-hop (entity, relation, answer) facts, such as (France, capital, Paris), formatted as completion prompts across 16 relations including capitals, authors, birth years, and chemical symbols~(Appendix~\ref{app:data}, \cref{tab:relations}). We split the dataset 70/15/15\% into train, validation, and test sets by entity so no entity appears in more than one split, though common answers such as countries or years can recur. Following prior work on factual recall~\citep{meng2022locating,geva2023dissecting}, we extract and patch each entity's final-token residual-stream state (its factual key) at an early-to-middle layer~(\cref{fig:overview}). For each pair $(A, B)$, we fit Plato's Key on training prompts that both models answer correctly zero-shot and choose the transfer layers $(\ell_A, \ell_B)$ on the validation split.

\paragraph{Metrics.}
In \cref{sec:transfer,sec:scale}, we test on held-out prompts that both $A$ and $B$ answer correctly zero-shot. We pair two prompts with the same relation and different entities, patch $A$'s mapped entity state into $B$'s prompt~(\cref{sec:method}), and check whether $B$ outputs $A$'s answer under greedy decoding. We call the fraction of successful flips \textit{transfer accuracy}, $\mathrm{Acc}(A \to B)$. Since patching a single state does not always flip the answer even inside one model, we normalize by \textit{within-model transfer accuracy} $\mathrm{Acc}(B \to B)$, where $B$ patches in its own state from the donor's prompt, and report per-pair \textit{retention}, $\mathrm{Acc}(A \to B) / \mathrm{Acc}(B \to B)$. Unless noted otherwise, we report medians across all 132 directed model pairs.

\subsection{Functional Transfer Across Families and Scales}
\label{sec:transfer}

We first test functional transfer between model pairs across families and scales, and then compare Plato's Key with more expressive maps.

\paragraph{Transfer across families and scales.}
As \cref{fig:transfer_summary}a shows, Plato's Key retains a median 72.5\% of within-model transfer accuracy, reaching 40.3\% raw cross-model accuracy versus 56.5\% within-model~(full matrix in Appendix~\ref{app:results}, \cref{fig:matrix}). Across distinct model families, median retention is 72.8\%, reaching 89.3\% on Gemma-2-9B $\to$ GLM-4-9B. Within the same family, the best pair reaches 92.4\% on Llama-3.1-8B $\to$ Llama-3.2-3B, where Llama-3.2-3B was pruned and distilled from Llama-3.1-8B~(Appendix~\ref{app:data}, \cref{tab:models}). Across model scales from 1.5B to 27B parameters, functional transfer achieves 68.5--73.1\% median retention even when parameter counts differ by 1.5--18$\times$~(\cref{fig:transfer_summary}a).

Controls and generalization checks confirm that transfer reflects the fitted map rather than memorization or arbitrary state swaps. Across 20 representative pairs, five negative controls such as random rotations, shuffled pairs, and wrong-donor swaps all stay at or below 1.7\% transfer accuracy~(Appendix~\ref{app:data}). Plato's Key generalizes beyond training answers and relations, achieving 63.5\% retention on unseen target answers and 36.1\% transfer accuracy on unseen relations, compared to 40.1\% when trained on all relations. The transfer accuracy also stays within 1.2 percentage points when we test on unseen prompt paraphrases or on instruction-tuned models~(Appendix~\ref{app:results}, \cref{tab:generalization}).

\paragraph{Comparison to more expressive maps.}
To test whether more expressive maps outperform Plato's Key and close the remaining gap to within-model transfer accuracy, we compare \cref{eq:map} at the same layers against ridge regression, residual MLPs, relative representations, whitened Procrustes, and end-to-end Kullback--Leibler (KL) stitching adapters, as well as least-squares Procrustes and unsupervised optimal transport~(\cref{fig:transfer_summary}b; Appendix~\ref{app:results}, \cref{tab:maps_132}). We find that matching activation norm matters more than adding map expressiveness. Maps fit by least squares shrink imperfectly aligned states toward $\mu_B$~(Appendix~\ref{app:data}), dropping unrescaled ridge regression, residual MLPs, and least-squares Procrustes to 91.0--94.5\% of Plato's Key. After norm rescaling, ridge regression and residual MLPs reach 73.6\% retention, within 1.2 percentage points of Plato's Key, while relative representations reach 74.0\% and gradient-trained KL stitching adapters perform comparably on a cross-family subset~(\cref{fig:transfer_summary}b, \cref{tab:maps_132}). Since we patch only the entity's final token, the remaining gap to within-model transfer likely reflects tokenization differences and entity information stored at earlier tokens.

\subsection{A Compact, Shared Space Across Models}
\label{sec:scale}

\begin{figure}[t]
  \centering
  \includegraphics[width=\linewidth]{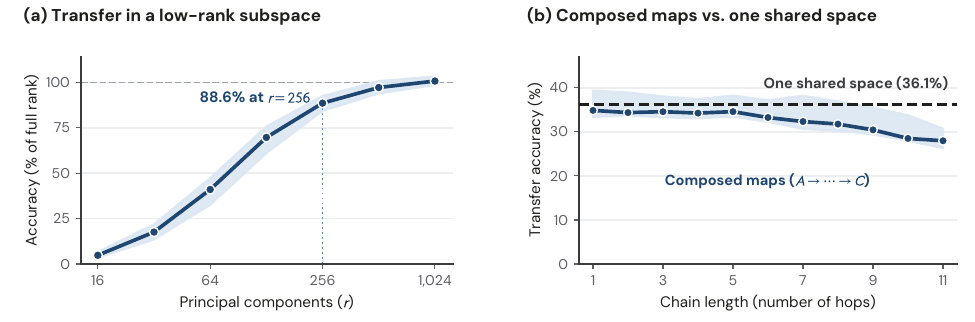}
  \caption{\textbf{Factual geometry lives in a compact subspace and composes across models.} (a)~Top-$r$ principal components retain 88.6\% of full-rank accuracy at $r = 256$; the shaded band shows the interquartile range. (b)~Chaining up to 11 maps preserves transfer without running intermediate models; one shared space matches direct transfer at the same fixed layers~(\cref{tab:chains_gpa}).}
  \label{fig:subspace_chains_main}
\end{figure}

Next, we test whether functional transfer succeeds in a low-rank subspace, whether independently fit maps compose across intermediate models, and whether all 12 models align into one shared space.

\paragraph{Low-rank factual subspace.}
To see how many dimensions carry transferable entity information across hidden widths from 1,536 to 5,120, we project each model's centered states onto its top $r$ principal components, fit \cref{eq:map} in that $r$-dimensional subspace, and project back to the recipient's full space. Using just $r = 256$ dimensions (5--17\% of each model's width) retains 88.6\% of full-rank accuracy, and $r = 1{,}024$ matches full-rank transfer at 100.7\%~(\cref{fig:subspace_chains_main}a). A few hundred directions carry most of the transferable signal, consistent with strong transfer across large width gaps and prior findings of linear and low-dimensional subspace structure in LLMs~\citep{park2024linear,hernandez2024,sakata2025entity}.

\paragraph{Multi-hop composition.}
If different models share one underlying geometry rather than separate alignments for each pair, independently fit maps should compose across intermediate models. To test this, we chain $f_{BC}(f_{AB}(z_A))$. Across all 1,320 ordered triples, composed maps retain 97.9\% of direct $A \to C$ accuracy. To test whether composition relies on fitting both maps on the same training entities, we also fit $f_{AB}$ and $f_{BC}$ on disjoint halves of the training entities. Across a representative subset of 143 model triples, composed maps still retain 73.3\% of direct $A \to C$ accuracy fit on half the training entities, and longer chains continue to transfer across up to 11 hops on 12 paths~(\cref{fig:subspace_chains_main}b; Appendix~\ref{app:results}, \cref{tab:chains_gpa}).

\paragraph{One shared space for all 12 models.}
We can also align all 12 models into one shared space using one map per model instead of 132 pairwise maps~(\cref{fig:shared_geometry}). Instead of choosing a separate layer pair for each donor and recipient, we fix each model at its median validation-selected layer and use Generalized Procrustes Analysis (GPA)~\citep{gower1975,haxby2011}, which repeatedly aligns all 12 models to a shared average representation and updates that average~(Appendix~\ref{app:data}). To transfer from $A$ to $B$, we map $A$ into this shared space and apply the inverse map into $B$. Routing through the shared space reaches 37.8\% median transfer accuracy, versus 36.0\% for direct pairwise maps at the same fixed layers~(Appendix~\ref{app:results}, \cref{tab:chains_gpa}). On the 12 multi-hop paths in \cref{fig:subspace_chains_main}b, the shared space similarly reaches 36.1\% versus 34.9\% for direct transfer.

\subsection{Recovering Dark Memories}
\label{sec:dark}

\begin{figure}[t]
  \centering
  \includegraphics[width=\linewidth]{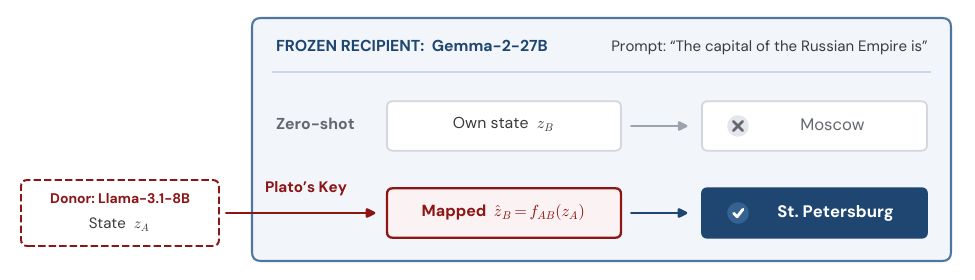}
  \caption{\textbf{Plato's Key recovers dark memories.} Frozen Gemma-2-27B answers ``Moscow'' zero-shot, even though 3-shot examples and paraphrases show it already stores ``St.~Petersburg''. Patching in Llama-3.1-8B's mapped state $\hat{z}_B$ recovers ``St.~Petersburg'' on the zero-shot prompt.}
  \label{fig:dark_main}
\end{figure}

Finally, we show that a mapped donor state helps a recipient recall facts it stores but misses zero-shot~\citep{gekhman2025insideout}.

\paragraph{Identifying dark memories.}
Across all 132 model pairs, we collect 19,715 held-out cases where donor $A$ answers correctly zero-shot and recipient $B$ fails. Inspired by \citet{gekhman2025insideout}, we probe $B$ with 3-shot and paraphrase prompts to check whether each missed fact is stored. Nearly half of these misses (9,399 cases, 47.7\%) are recalled under at least one probe and labeled \textit{dark memories}, while the remaining 10,316 are labeled \textit{other failures}~(\cref{fig:dark_main}; Appendix~\ref{app:data}).

\paragraph{Dark-memory recovery.}
Patching the mapped donor state into $B$'s failing prompt recovers 24.5\% of dark memories, compared to 15.9\% of other failures and 9.2\% for the strongest negative control~(Appendix~\ref{app:results}, \cref{tab:dark_132}). Since seen answers and the failing prompt's text contribute to this rate, we run two stricter checks. First, restricting to unseen target answers alone makes recovery 4.1$\times$ higher for dark memories than for other failures (19.7\% vs.\ 4.8\%). Second, to remove the entity's text from the prompt, we patch the mapped state into a different-entity prompt from the same relation. All negative controls then fall from 9.2\% to at most 0.62\%, while unseen-answer recovery remains 4.2$\times$ higher for dark memories (9.1\% vs.\ 2.2\%; Appendix~\ref{app:results}, \cref{fig:dark_matrix,tab:dark_132}). Patching $B$'s own failing-prompt state into that different-entity prompt also recovers 11.8\% of unseen-answer dark memories, showing that $B$'s internal key is already present yet fails to trigger readout in the original prompt. Since the recipient's weights stay frozen, this 4$\times$ higher recovery on dark memories is consistent with the mapped donor state helping $B$ retrieve facts it already stores.

\section{Conclusion}
\label{sec:conclusions}

We introduced Plato's Key, a closed-form affine map that enables one frozen LLM to use another's hidden state as its own after only centering, orthogonal alignment, and uniform scaling. Across 12 base LLMs spanning eight families and 1.5B--27B parameters, Plato's Key retains a median 72.5\% of within-model transfer accuracy, matches more expressive maps, aligns all 12 models into one shared space, and recovers 24.5\% of dark memories. These results provide functional evidence that diverse pretrained LLMs share a common factual geometry.

\paragraph{Limitations.} Our evaluation focuses on single-hop factual recall at a single entity token, rather than multi-hop reasoning or open-ended generation. Since we evaluate only English prompts and autoregressive LLMs trained on overlapping web corpora, separating shared world structure from shared training data will require testing across modalities or across models trained from disjoint datasets.

\paragraph{Future work.} An open question is whether this shared geometry extends beyond factual recall to multi-hop reasoning, post-trained LLMs, larger models, and other modalities. On the systems side, lightweight alignment maps could enable porting knowledge without retraining and reusing hidden states across model scales for cheaper inference. Today, separate models collaborate through the bottleneck of discrete text. Plato's Key points toward a future with a direct communication channel between models in latent space.

\section*{Acknowledgments}
We thank Simran Arora, Nasim Borazjanizadeh, E. Kelly Buchanan, Francois Chaubard, Cloris Cheng, Catherine Deng, Rajat Dwaraknath, Roberto Garcia, Junmiao Hu, Ishan Khare, Hermann Kumbong, Sam Layton, Iddah Mlauzi, Divya Nori, Jon Saad-Falcon, Shannon Sequeira, John Hua Yao, Michael Zhang, and Linfeng Zhao for their helpful feedback and discussions.

{\setlength{\bibsep}{2.2pt plus 0.5pt}%
\bibliography{references}}
\bibliographystyle{unsrtnat}

\clearpage
\appendix
\setcounter{topnumber}{2}
\makeatletter
\renewcommand\paragraph{\@startsection{paragraph}{4}{\z@}{2.0ex \@plus1ex \@minus.2ex}{-1em}{\normalfont\normalsize\bfseries}}
\makeatother

\section{Models and Experimental Details}
\label{app:data}

\begin{table}[ht]
  \centering
  \caption{\textbf{Evaluated base LLM checkpoints.} Models span eight open-weight families~\citep{grattafiori2024llama,meta2024llama32,qwen2024qwen25,gemmateam2024gemma2,jiang2023mistral,tii2024falcon3,deepseekai2024deepseekllm,glm2024chatglm,granite2024granite}. Llama-3.2-3B was pruned from Llama-3.1-8B and distilled from Llama-3.1-8B and 70B, and Gemma-2-9B also used distillation during pretraining. \textit{Recalled} and \textit{Rate} report zero-shot factual recall on the 8,800 facts.}
  \label{tab:models}
  \footnotesize
  \setlength{\tabcolsep}{4pt}
  \resizebox{\textwidth}{!}{%
  \begin{tabular}{llcccccc}
    \toprule
    Model & Hugging Face checkpoint & Revision & Parameters & Layers & Width & Recalled & Rate (\%) \\
    \midrule
    Llama-3.2-3B & \texttt{meta-llama/Llama-3.2-3B} & \texttt{13afe51} & 3,212,749,824 & 28 & 3,072 & 5,895 & 67.0 \\
    Llama-3.1-8B & \texttt{meta-llama/Llama-3.1-8B} & \texttt{d04e592} & 8,030,261,248 & 32 & 4,096 & 6,743 & 76.6 \\
    Qwen2.5-1.5B & \texttt{Qwen/Qwen2.5-1.5B} & \texttt{8faed76} & 1,543,714,304 & 28 & 1,536 & 3,722 & 42.3 \\
    Qwen2.5-7B & \texttt{Qwen/Qwen2.5-7B} & \texttt{d149729} & 7,615,616,512 & 28 & 3,584 & 5,362 & 60.9 \\
    Qwen2.5-14B & \texttt{Qwen/Qwen2.5-14B} & \texttt{97e1e76} & 14,770,033,664 & 48 & 5,120 & 6,413 & 72.9 \\
    Gemma-2-9B & \texttt{google/gemma-2-9b} & \texttt{33c1930} & 9,241,705,984 & 42 & 3,584 & 6,433 & 73.1 \\
    Gemma-2-27B & \texttt{google/gemma-2-27b} & \texttt{938270f} & 27,227,128,320 & 46 & 4,608 & 6,817 & 77.5 \\
    Mistral-7B & \texttt{mistralai/Mistral-7B-v0.3} & \texttt{caa1feb} & 7,248,023,552 & 32 & 4,096 & 6,228 & 70.8 \\
    Falcon3-7B & \texttt{tiiuae/Falcon3-7B-Base} & \texttt{bf3d7ed} & 7,455,550,464 & 28 & 3,072 & 4,829 & 54.9 \\
    DeepSeek-7B & \texttt{deepseek-ai/deepseek-llm-7b-base} & \texttt{7683fea} & 6,910,365,696 & 30 & 4,096 & 5,445 & 61.9 \\
    GLM-4-9B & \texttt{zai-org/glm-4-9b-hf} & \texttt{b44e98f} & 9,399,951,360 & 40 & 4,096 & 3,860 & 43.9 \\
    Granite-3.1-2B & \texttt{ibm-granite/granite-3.1-2b-base} & \texttt{bcf4e33} & 2,533,525,504 & 40 & 2,048 & 4,804 & 54.6 \\
    \bottomrule
  \end{tabular}}
\end{table}

\begin{table}[ht]
  \centering
  \caption{\textbf{Factual recall dataset across 16 relations (8,800 facts).} Each fact (entity, relation, answer) is formatted with its default prompt template ($t_0$) prefixed by ``Fact:~'' so the entity is never the first token, alongside two held-out paraphrase templates ($t_1, t_2$) per relation.}
  \label{tab:relations}
  \footnotesize
  \setlength{\tabcolsep}{4pt}
  \resizebox{\textwidth}{!}{%
  \begin{tabular}{lrlll}
    \toprule
    Relation & Count & Default prompt template ($t_0$) & Example entity & Answer \\
    \midrule
    place of birth & 1,596 & Fact: \{entity\} was born in the city of & Max Planck & Kiel \\
    author & 1,324 & Fact: \{entity\} was written by & the novel Animal Farm & George Orwell \\
    country & 940 & Fact: \{entity\} is located in the country of & Kyoto University & Japan \\
    birth year & 890 & Fact: \{entity\} was born in the year & Leonardo da Vinci & 1452 \\
    citizenship & 689 & Fact: \{entity\} is a citizen of the country of & Tapio Kantanen & Finland \\
    director & 643 & Fact: \{entity\} was directed by & Citizen Kane & Orson Welles \\
    publication year & 581 & Fact: \{entity\} was first published in the year & the novel Moby-Dick & 1851 \\
    death year & 539 & Fact: \{entity\} died in the year & Leonardo da Vinci & 1519 \\
    capital & 350 & Fact: The capital of \{entity\} is & France & Paris \\
    Nobel Prize year & 329 & Fact: \{entity\} was awarded the Nobel Prize in the year & Max Planck & 1918 \\
    father & 294 & Fact: The father of \{entity\} was named & Alexander the Great & Philip II of Macedon \\
    founding year & 177 & Fact: \{entity\} was founded in the year & Harvard University & 1636 \\
    release year & 139 & Fact: \{entity\} was released in the year & the film Titanic & 1997 \\
    mother & 113 & Fact: The mother of \{entity\} was named & George W. Bush & Barbara Bush \\
    atomic number & 98 & Fact: The atomic number of \{entity\} is & Oxygen & 8 \\
    chemical symbol & 98 & Fact: The chemical symbol of \{entity\} is & Oxygen & O \\
    \midrule
    \textbf{Total} & \textbf{8,800} & \multicolumn{3}{l}{Split 70/15/15\% into entity-disjoint train, validation, and test sets} \\
    \bottomrule
  \end{tabular}}
\end{table}

\paragraph{Dataset and prompts.}
We build 8,800 single-hop (entity, relation, answer) facts from Wikidata~\citep{vrandecic2014wikidata} covering 6,345 entity strings (6,317 unique entities after normalization) and 16 relations~(\cref{tab:relations}). We split the facts 70/15/15\% into train, validation, and test sets so that no entity appears in more than one split. Every fact uses a default template ($t_0$) prefixed with ``Fact:~'' so the entity is never the first token, plus two held-out paraphrase templates ($t_1, t_2$) per relation.

\paragraph{Inference and patching.}
All 12 models run frozen in \texttt{bfloat16} with greedy decoding (up to 24 tokens, stopping at a newline). Outputs are graded deterministically against the target answer and accepted aliases. During the forward pass on the prompt, we extract and patch residual-stream hidden states at the output of layer $\ell$ on the entity's final token.

\paragraph{Layer selection.}
For each model, we run attention knockout~\citep{geva2023dissecting} on training prompts to find where later layers start reading out the answer, and keep only earlier layers as candidates. To choose $(\ell_A, \ell_B)$ for each model pair, we evaluate validation swaps over each recipient's early-to-middle candidate window ($\ell_B \ge 5$). Validation selects middle donor layers (median 42\% depth) and early-to-middle recipient layers (median 28\% depth). Selecting layers instead by representational similarity (CKA, mKNN, or Procrustes distance) across all layers before readout often picks very early layers ($\ell_B \le 2$) and drops median raw transfer accuracy to 9.1--28.4\%~(\cref{tab:generalization}).

\paragraph{Controls and generalization.}
On a 20-pair subset covering all 12 models, we run unseen-answer checks, paraphrase checks ($t_1, t_2$), and five negative controls: unrotated states, random rotations, maps fit on shuffled training pairs within the same relation, patching another entity's mapped state, and the recipient's mean state for that relation. We also evaluate 4-fold held-out relation splits across all 132 pairs~(\cref{tab:generalization}) and three instruction-tuned models (Llama-3.1-8B-Instruct, Qwen2.5-7B-Instruct, and Gemma-2-9B-it) on completion prompts.

\paragraph{Map fitting and baselines.}
We fit closed-form maps in \texttt{float64} (and train neural and stitching baselines in \texttt{float32}) on training prompts that both models answer correctly zero-shot, after removing duplicate prompts and norm outliers, and cast mapped states to \texttt{bfloat16} at inference. Plato's Key runs thin SVD $R = UV^\top$ without rank truncation, which preserves distances and angles on all of $\mathbb{R}^{d_A}$ when $d_A \le d_B$ ($R^\top R = I_{d_A}$) and projects orthogonally onto a $d_B$-dimensional subspace when $d_A > d_B$ ($R R^\top = I_{d_B}$). At the same validation-selected layers, we compare against least-squares Procrustes~\citep{schonemann1970fitting,umeyama1991least}, regularized linear alignment via ridge regression~\citep{hoerl1970ridge,mikolov2013exploiting}, whitened Procrustes~\citep{artetxe2018generalizing}, standardization plus orthogonal Procrustes~\citep{maiorca2023latent}, relative representations~\citep{moschella2023relative}, a 1,024-unit GELU residual MLP initialized from ridge regression and trained with AdamW and early stopping, unsupervised optimal transport~\citep{grave2019unsupervised,alvarezmelis2018gromov} in the top 256 principal components, and end-to-end KL stitching adapters initialized from Plato's Key~(\cref{tab:maps_132}). Least-squares Procrustes sets the scale to $s_{\mathrm{tr}} = \operatorname{tr}(\Sigma) / \|\tilde{Z}_A\|_F^2$. By Cauchy--Schwarz, $\operatorname{tr}(\Sigma) = \langle \tilde{Z}_B, R\tilde{Z}_A \rangle_F \le \|\tilde{Z}_B\|_F \|R\tilde{Z}_A\|_F \le \|\tilde{Z}_B\|_F \|\tilde{Z}_A\|_F$, so $s_{\mathrm{tr}} \le \|\tilde{Z}_B\|_F / \|\tilde{Z}_A\|_F = s$ at any width, pulling imperfectly aligned states toward $\mu_B$.

\paragraph{Shared GPA space and multi-hop composition.}
To place all 12 models in one shared space~(\cref{tab:chains_gpa}), we fix each model at its median validation-selected recipient layer, project centered training states onto its top 1,536 principal components, normalize by root-mean-square norm, and iteratively align all 12 models to their shared average (pooling training prompts recalled by each model). For each of the 1,320 model triples $(A, B, C)$, we reuse one layer $\ell_B$ for $f_{AB}$ and $f_{BC}$ and compare $f_{BC} \circ f_{AB}$ against direct $A \to C$ at the same endpoint layers without running $B$. On 12 fixed-layer multi-hop paths, we also test entity-disjoint chains up to 4 hops by fitting each hop on a separate slice of training entities~(\cref{tab:chains_gpa}).

\begin{figure}[ht]
  \centering
  \includegraphics{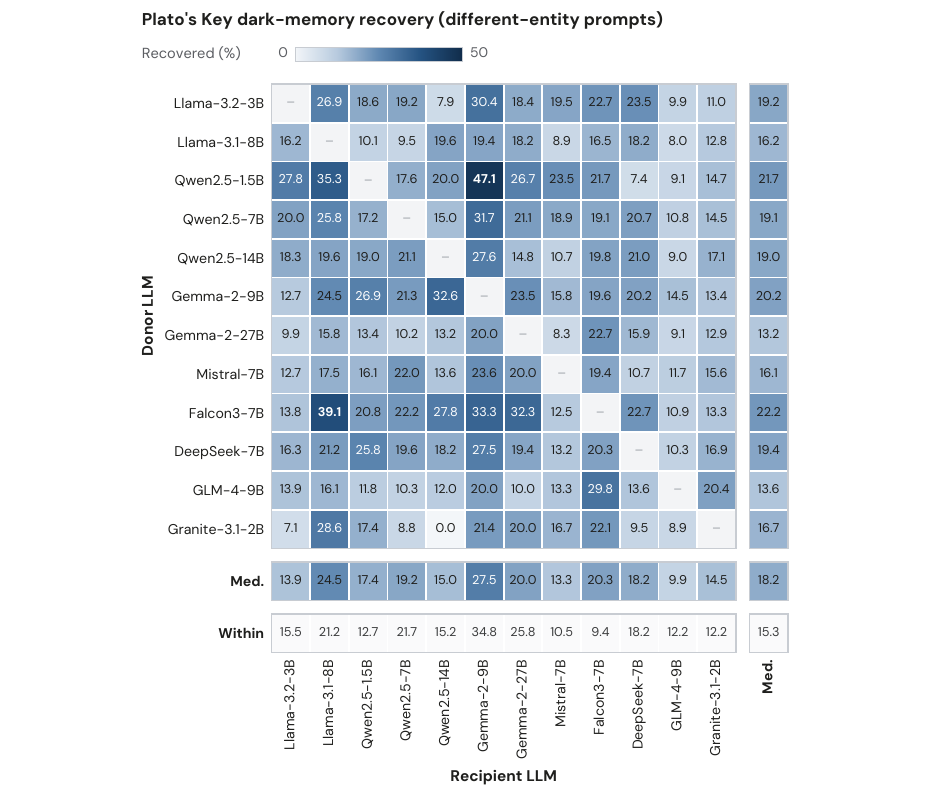}
  \caption{\textbf{Dark-memory recovery across all 12 models (different-entity prompts).} Percentage of recipient dark memories recovered across all 132 pairs (pair median 18.2\%, pooled 15.5\%). Margin strips show medians (\textit{Med.}) and within-model recovery (\textit{Within}, pair median 15.3\%, pooled 15.1\%; \cref{tab:dark_132}).}
  \label{fig:dark_matrix}
\end{figure}

\paragraph{Dark-memory checks.}
Across 19,715 held-out cases from all 132 model pairs where donor $A$ succeeds zero-shot and recipient $B$ fails~(\cref{fig:dark_matrix,tab:dark_132}), we check whether $B$ still stores the answer using 3-shot prompts with three same-relation training examples and paraphrase prompts using templates $t_1, t_2$. Misses recalled by either check are labeled \textit{dark memories} (9,399 cases), and the rest \textit{other failures} (10,316 cases). Since two checks do not catch every stored fact, some \textit{other failures} may still be stored in $B$. In \cref{tab:dark_132}, \textit{Within-model} patches $B$'s own state from the failing prompt into the target prompt.

\clearpage
\section{Additional Experimental Results}
\label{app:results}

\begin{figure}[ht]
  \centering
  \includegraphics{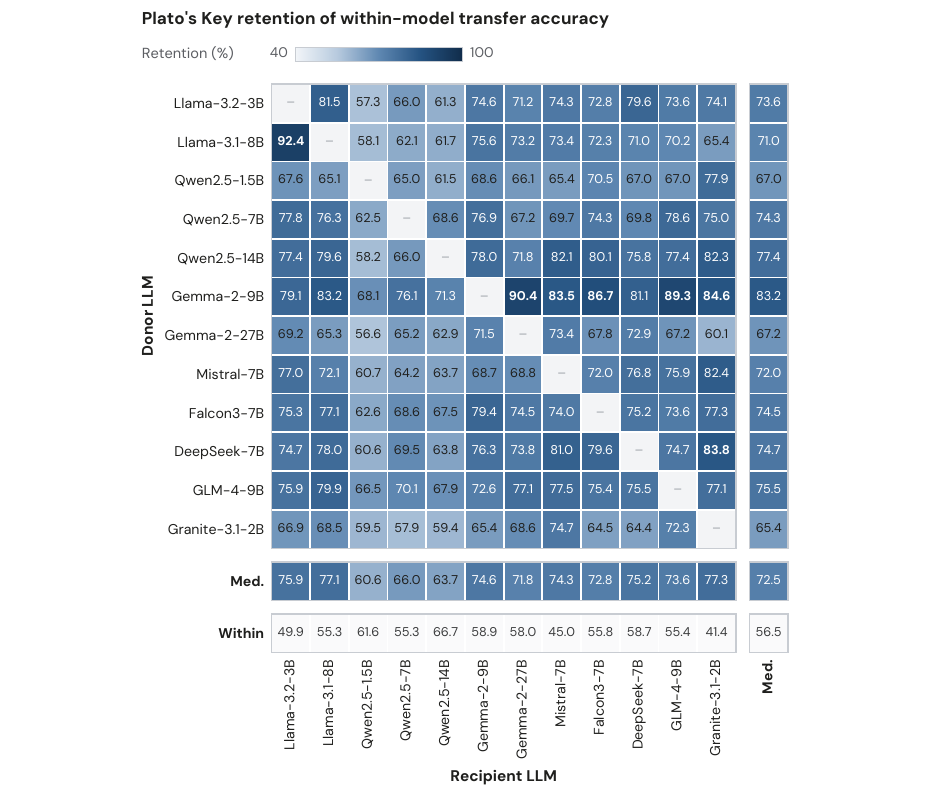}
  \caption{\textbf{Pairwise factual transfer across all 12 models.} Percentage of within-model transfer accuracy retained across all 132 pairs (median 72.5\%, raw 40.3\%). Margin strips show row, column, and 132-pair medians (\textit{Med.}) alongside recipient within-model transfer accuracy (\textit{Within}, 132-pair median 56.5\%).}
  \label{fig:matrix}
\end{figure}

\begin{table}[ht]
  \centering
  \caption{\textbf{Generalization checks and layer-selection criteria.} Top rows evaluate maps fit on default prompt template $t_0$ under unseen relations, unseen answers, unseen paraphrases, and instruction-tuned models. Bottom rows compare layer-selection rules across all 132 model pairs.}
  \label{tab:generalization}
  \footnotesize
  \setlength{\tabcolsep}{4pt}
  \resizebox{\textwidth}{!}{%
  \begin{tabular}{l>{\raggedright\arraybackslash}p{4.05cm}cc>{\raggedright\arraybackslash}p{4.4cm}}
    \toprule
    Suite & Setting & Plato's Key (\%) & Reference (\%) & Notes \\
    \midrule
    Generalization & Unseen relations (4-fold CV, 132 pairs) & 36.1 & 40.1 (all relations) & 90.9\% of all-relation accuracy (cross-family 90.5\%, controls $\le 2.0\%$) \\
    Generalization & Unseen target answers (20 pairs) & 31.1 & 48.9 (within-model) & 63.5\% of within-model transfer accuracy \\
    Generalization & Unseen paraphrases $t_1, t_2$ (fixed $t_0$ map, 20 pairs) & 39.6--41.4 & 55.6--56.5 (within-model) & Default $t_0 \to t_0$: 40.8\%; median control $\le 0.95\%$ \\
    Generalization & Instruct $\leftrightarrow$ Instruct (6 cross-family pairs) & 42.4 & 42.0 (Base $\leftrightarrow$ Base) & Within-family Base $\leftrightarrow$ Instruct: 96.6\% retention \\
    \midrule
    Layer selection & Validation-selected (132 pairs) & \textbf{40.3} & 56.5 (within-model) & 72.5\% retention (early-to-middle candidate window) \\
    Layer selection & Fixed 30\% relative depth & 35.6 & 55.6 (within-model) & Trails validation-selected on 119/132 pairs \\
    Layer selection & Representational similarity (CKA, mKNN / Procrustes) & 26.6--28.4 / 9.1 & 35.8--39.9 (within-model) & Picks $\ell_B \le 2$ on 19--44 pairs, trailing on 125--127/132 \\
    \bottomrule
  \end{tabular}}
\end{table}

\begin{table}[ht]
  \centering
  \caption{\textbf{Comparison of alignment maps across all 132 model pairs.} All maps use the same validation-selected layers; the bottom row evaluates end-to-end KL stitching on 6 cross-family pairs. A separate batched evaluation gives 40.0\% versus 40.3\% raw accuracy for Plato's Key (PK), while median retention stays 72.5\%.}
  \label{tab:maps_132}
  \footnotesize
  \setlength{\tabcolsep}{4pt}
  \resizebox{\textwidth}{!}{%
  \begin{tabular}{lccccc}
    \toprule
    Map family & Transfer (\%) & Transfer IQR (\%) & Retention (\%) & vs.\ PK (\%) & vs.\ PK IQR (\%) \\
    \midrule
    Plato's Key (\cref{eq:map}) & 40.0 & 36.6--43.3 & 72.5 & 100.0 & 100.0--100.0 \\
    Relative representations (rescaled)~\citep{moschella2023relative} & 41.4 & 38.3--44.1 & 74.0 & 102.5 & 99.0--105.5 \\
    Residual MLP (rescaled) & 41.2 & 37.8--44.1 & 73.6 & 102.5 & 98.8--105.9 \\
    Ridge regression (rescaled) & 40.8 & 36.5--44.2 & 73.6 & 102.1 & 98.4--105.7 \\
    Whitened Procrustes & 39.1 & 36.2--42.5 & 71.0 & 98.1 & 95.1--100.3 \\
    Standardization + Ortho.\ Procrustes (rescaled)~\citep{maiorca2023latent} & 38.6 & 34.6--41.5 & 68.9 & 96.0 & 92.2--100.6 \\
    Standardization + Ortho.\ Procrustes~\citep{maiorca2023latent} & 38.5 & 34.3--41.0 & 68.5 & 95.5 & 90.5--100.0 \\
    Least-squares Procrustes & 37.6 & 33.3--40.8 & 68.3 & 94.5 & 91.5--96.2 \\
    Ridge regression (unrescaled) & 36.0 & 31.4--39.5 & 65.6 & 91.0 & 86.7--95.4 \\
    Residual MLP (unrescaled) & 36.0 & 32.6--39.5 & 65.9 & 91.0 & 87.4--95.3 \\
    Wasserstein Procrustes (unsupervised) & 35.3 & 31.8--38.9 & 63.8 & 89.2 & 85.4--93.0 \\
    Relative representations (unrescaled)~\citep{moschella2023relative} & 35.6 & 32.7--38.7 & 64.7 & 89.0 & 85.7--91.8 \\
    Gromov--Wasserstein (unsupervised) & 35.1 & 29.2--38.8 & 63.1 & 88.5 & 83.2--92.6 \\
    \midrule
    \multicolumn{6}{l}{End-to-end KL stitching (6 pairs): PK / KL-Linear / KL-MLP = 40.8 / 40.6 / 41.2\% \quad (unseen answers: 29.8 / 29.6 / 30.1\%)} \\
    \bottomrule
  \end{tabular}}
\end{table}

\begin{table}[ht]
  \centering
  \caption{\textbf{Multi-hop composition and shared GPA space.} Top rows evaluate chaining independently fit maps across model triples and longer paths. Bottom rows compare routing through one shared Generalized Procrustes Analysis (GPA) space against direct pairwise maps, with each model fixed at its median validation-selected recipient layer.}
  \label{tab:chains_gpa}
  \footnotesize
  \setlength{\tabcolsep}{4pt}
  \begin{tabular}{l>{\raggedright\arraybackslash}p{4.5cm}cc>{\raggedright\arraybackslash}p{4.7cm}}
    \toprule
    Suite & Experiment & Median & IQR & Notes \\
    \midrule
    Triples (1,320) & Full chain $f_{BC} \circ f_{AB}$ vs.\ direct & 97.9\% & 95.7--99.7\% & 41.6\% vs.\ 42.6\% direct \\
    Triples (143 disjoint) & Entity-disjoint chain vs.\ direct (half training set) & 73.3\% & 67.0--78.7\% & 26.8\% vs.\ 36.9\% (control median 0.61\%) \\
    Multi-hop (12 paths) & 5-hop / 11-hop chains (fixed layers) & 34.6 / 28.0\% & -- & 1-hop direct: 34.9\%; 2/3/4-hop disjoint: 25.2 / 14.4 / 7.4\% \\
    \midrule
    GPA (132 pairs) & Direct pairwise (fixed layers) & 36.0\% & 32.9--40.3\% & Within-model median 57.1\% \\
    GPA (132 pairs) & Shared GPA space ($r=1{,}536$, 12 maps) & \textbf{37.8\%} & 34.2--40.9\% & Matches/beats direct on 101/132 pairs \\
    \bottomrule
  \end{tabular}
\end{table}

\begin{table}[ht]
  \centering
  \caption{\textbf{Dark-memory recovery across all 132 model pairs.} Pooled recovery across 19,715 held-out cases from all 132 model pairs where the donor answers correctly zero-shot and the recipient fails. Top rows patch into a different-entity prompt (removing the missed entity's text so negative controls stay at or below 0.62\%); bottom rows patch directly into the recipient's failing prompt (where negative controls reach up to 9.2\%).}
  \label{tab:dark_132}
  \footnotesize
  \resizebox{\textwidth}{!}{%
  \begin{tabular}{llcccc}
    \toprule
    Target prompt & Subset & $n$ & Plato's Key (\%) & Within-model (\%) & Best control (\%) \\
    \midrule
    Different-entity prompt & All dark memories & 9,399 & 15.5 & 15.1 & 0.62 \\
    Different-entity prompt & All other failures & 10,316 & 10.7 & 2.5 & 0.45 \\
    Different-entity prompt & Unseen-answer dark memories & 3,091 & 9.1 & 11.8 & 0.13 \\
    Different-entity prompt & Unseen-answer other failures & 3,968 & 2.2 & 1.6 & 0.08 \\
    \midrule
    Same failing prompt & All dark memories & 9,399 & 24.5 & 2.6 & 9.2 \\
    Same failing prompt & All other failures & 10,316 & 15.9 & 0.41 & 3.1 \\
    Same failing prompt & Unseen-answer dark memories & 3,091 & 19.7 & 2.5 & 7.5 \\
    Same failing prompt & Unseen-answer other failures & 3,968 & 4.8 & 0.15 & 1.5 \\
    \bottomrule
  \end{tabular}}
\end{table}

\end{document}